\documentclass[letterpaper,10pt,conference]{ieeeconf}
\IEEEoverridecommandlockouts
\usepackage[T1]{fontenc}
\usepackage[utf8]{inputenc}
\usepackage{amsmath}
\usepackage{newtxtext,newtxmath}
\usepackage{microtype}
\usepackage{graphicx}
\usepackage{booktabs}
\usepackage{flushend}
\usepackage{cite}
\usepackage[hyphens]{url}
\makeatletter
\let\NAT@parse\@undefined
\makeatother
\usepackage[hidelinks]{hyperref}
\graphicspath{{figures/}}
\hypersetup{
  pdftitle={Robotic Texture Recognition via Active Sliding with a Cilia-Inspired Magnetic Tactile Sensor},
  pdfauthor={Yu Sum Chen, Yanguang Chen, Chunyu Liu, Shuohan Chen, Ruihan Huang, Hao Ren, Yajing Shen},
  pdfkeywords={fabric recognition, magnetic tactile sensing, robotic sliding}
}

\begin{document}

\title{\bfseries Robotic Texture Recognition via Active Sliding\\with a Cilia-Inspired Magnetic Tactile Sensor}
\author{
  \authorblockN{\spaceskip=.26em\relax Yu~Sum~Chen\textsuperscript{1\#},
    Yanguang~Chen\textsuperscript{1\#},
    Chunyu~Liu\textsuperscript{1},
    Shuohan~Chen\textsuperscript{2},
    Ruihan~Huang\textsuperscript{2},
    Hao~Ren\textsuperscript{1,3*},
    Yajing~Shen\textsuperscript{1,3*}}
  \authorblockA{\small\textsuperscript{1}Department of Electronic and Computer Engineering, The Hong Kong University of Science and Technology, Hong Kong, China\\
    \small\textsuperscript{2}School of Artificial Intelligence, Shenzhen University, Shenzhen, China\\
    \small\textsuperscript{3}HKUST Shenzhen Research Institute, The Hong Kong University of Science and Technology, Shenzhen}
  \authorblockA{\footnotesize\textsuperscript{\#}These authors contributed equally.
    \quad\textsuperscript{*}Correspondence to Yajing Shen (\href{mailto:eeyajing@ust.hk}{eeyajing@ust.hk}).}
}

\maketitle
\thispagestyle{empty}
\pagestyle{empty}

\begin{abstract}
Advances in tactile sensing allow robots to estimate normal and shear forces at the fingertips
and detect incipient slip during grasping. For fabric recognition, sensing both the fine relief
of yarn crossings and loops and their spacing along a scan path remains challenging. We propose
a cilia-inspired magnetic tactile sensor that probes fabric texture through active sliding. As
the sidewall of a compliant cilium slides over the fabric, the cilium bends and displaces an
embedded permanent magnet. A Hall sensor at the base records the resulting changes in the
three-axis magnetic field. Our classifier, CERA-Net, uses a learned gate to combine local
waveform features from causal temporal convolutions with context from a recurrent encoder. We
collected 2,200 robotic scans from 25 fabric specimens, one per class. Using one magnetic field
component, CERA-Net achieved 96.82\% accuracy on 440 held-out full scans. In offline replay, an
early-decision rule reduced mean observation time by 62.3\%, from 14.71 to 5.55~s, with 93.86\%
overall accuracy. These results show that a single sliding cilium provides enough information to
distinguish the tested fabrics before the end of most scans.
\end{abstract}

\begin{keywords}
fabric recognition, magnetic tactile sensing, robotic sliding
\end{keywords}

\section{Introduction}
\label{sec:intro}

In recent years, tactile sensors have advanced rapidly, enabling robots to use feedback on
contact forces and incipient slip for adaptive grasping. Capacitive and magnetic skins can
resolve normal and shear forces~\cite{boutry2018,yan2021}, and optical fingertips can estimate
contact force from marker displacements~\cite{yuan2017}. Dong et al. used optical feedback on
incipient slip to adjust grip force while turning a bottle cap~\cite{dong2019}. A
three-dimensional piezoresistive skin can also estimate an object's elastic modulus and surface
curvature~\cite{liu2024}. For fabric recognition, sliding extends tactile sampling beyond one
contact patch to successive yarn crossings or loops along the scan path.

Pressing a GelSight sensor against fabric reveals the yarn pattern within its contact
patch~\cite{luo2018}. During sliding, textures can produce vibrations in a fluid-filled
fingertip~\cite{fishel2012} or resistance changes in an electronic skin with mechanically gated
conducting channels~\cite{li2022}. Wang et al. classified seven fabrics from the frequency
spectra of a sliding capacitive fingertip. At one grip-pressure setting, two cotton fabrics
overlapped in a three-dimensional projection of the spectral features~\cite{wang2022}. Using a
curved magnetic fingertip, Yan et al. recorded periodic signals as the fingertip passed over
corduroy ribs and distinguished 60 fabric types with a bidirectional recurrent
network~\cite{yan2022}.

For a repeating textile pattern, the frequency of the tactile response depends on feature
spacing and sliding speed~\cite{bai2023}. A whole-scan magnitude spectrum captures the
periodicity of the response while omitting Fourier phase. The time trace preserves the order and
timing of local responses along the scan path. We therefore test whether fabric specimens can be
distinguished from a single-axis magnetic signal recorded as the distal sidewall of a compliant
cilium slides across each specimen at a fixed speed.

\begin{figure}[!t]
  \centering
  \includegraphics[width=.96\columnwidth]{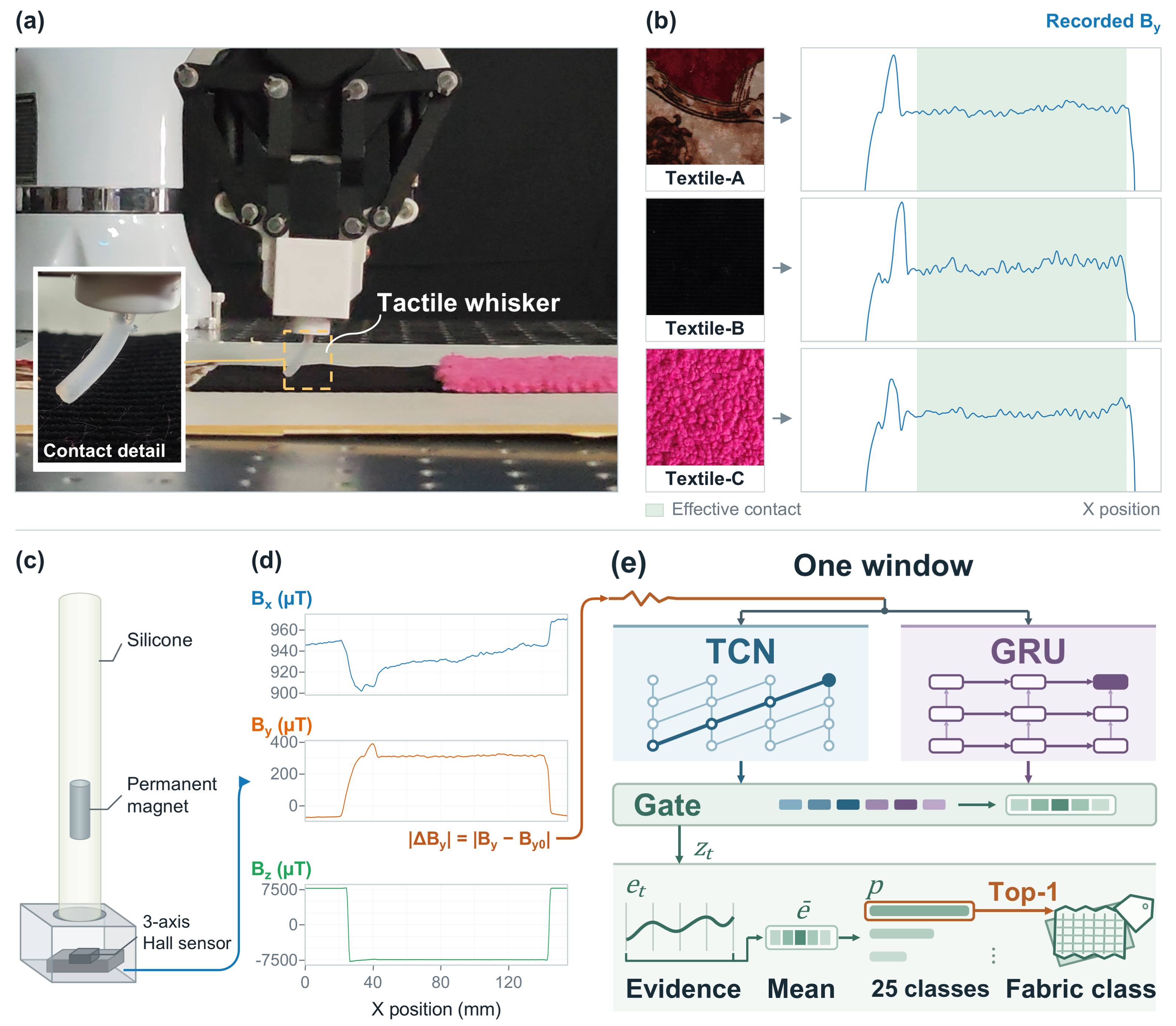}
  \caption{System overview. (a) Robotic scanning setup. (b) Fabric samples and example responses.
(c) Magnetic sensing element. (d) Three-axis Hall signals and classifier input. (e)
Single-window CERA-Net classification.}
  \label{fig:overview}
\end{figure}

Our group previously distinguished ground textures by measuring magnetic field changes as a
flexible electronic antenna bent during contact~\cite{ren2025}. We use the same sensing
principle in a cilia-inspired magnetic tactile sensor for active sliding on fabrics
(Fig.~\ref{fig:overview}). The distal sidewall of a single silicone cilium makes localized
contact with the fabric and is designed to reach an exposed flank below adjacent surface crests
(Fig.~\ref{fig:sensor}). As the cilium bends, a magnet embedded near its root moves relative to
a fixed three-axis Hall sensor at the base.

Previous models have used attention over sequences of GelSight images to recognize cloth
textures~\cite{cao2020} and recurrent networks to combine features from successive tactile-array
readings~\cite{taunyazov2019}. Our Causal Evidence Retention and Accumulation Network (CERA-Net)
takes the magnitude of the baseline-corrected $y$-axis magnetic signal as input. Following
parallel convolutional and recurrent designs for time-series classification~\cite{karim2018}, we
use a causal temporal convolutional network (TCN) to extract local waveform
features~\cite{lea2017} and a unidirectional gated recurrent unit (GRU) to encode preceding
samples within each window~\cite{cho2014}. Inspired by complementary feature
weighting~\cite{dai2021}, we learn a gate that blends the two sets of features channel by
channel at each sample. Within each window, the network retains part of its previous evidence
state and adds new evidence from the fused features.

We collected 2,200 one-way robotic scans from 25 fabric specimens, one per class. On 440
complete scans held out by capture group, CERA-Net achieved 96.82\% accuracy, compared with
95.23\% for GRU-only and 84.32\% for TCN-only. In offline replay, an early-decision rule with
full-scan fallback reduced mean observation time from 14.71 to 5.55~s at 93.86\% overall
accuracy.

Section~\ref{sec:sensor} describes the sensor design and signal generation, then verifies the
response by comparing signal peak spacing with the known pitch of triangular ridges.
Section~\ref{sec:cera} presents CERA-Net, and Section~\ref{sec:experiments} reports the
classification experiments on full and partial scans. Sections~\ref{sec:discussion}
and~\ref{sec:conclusion} discuss the results and conclude the paper.

\section{Cilia-inspired magnetic tactile sensing}
\label{sec:sensor}

\subsection{Design and Operating Principle}
\label{subsec:design}

\begin{figure}[!t]
  \centering
  \includegraphics[width=.84\columnwidth]{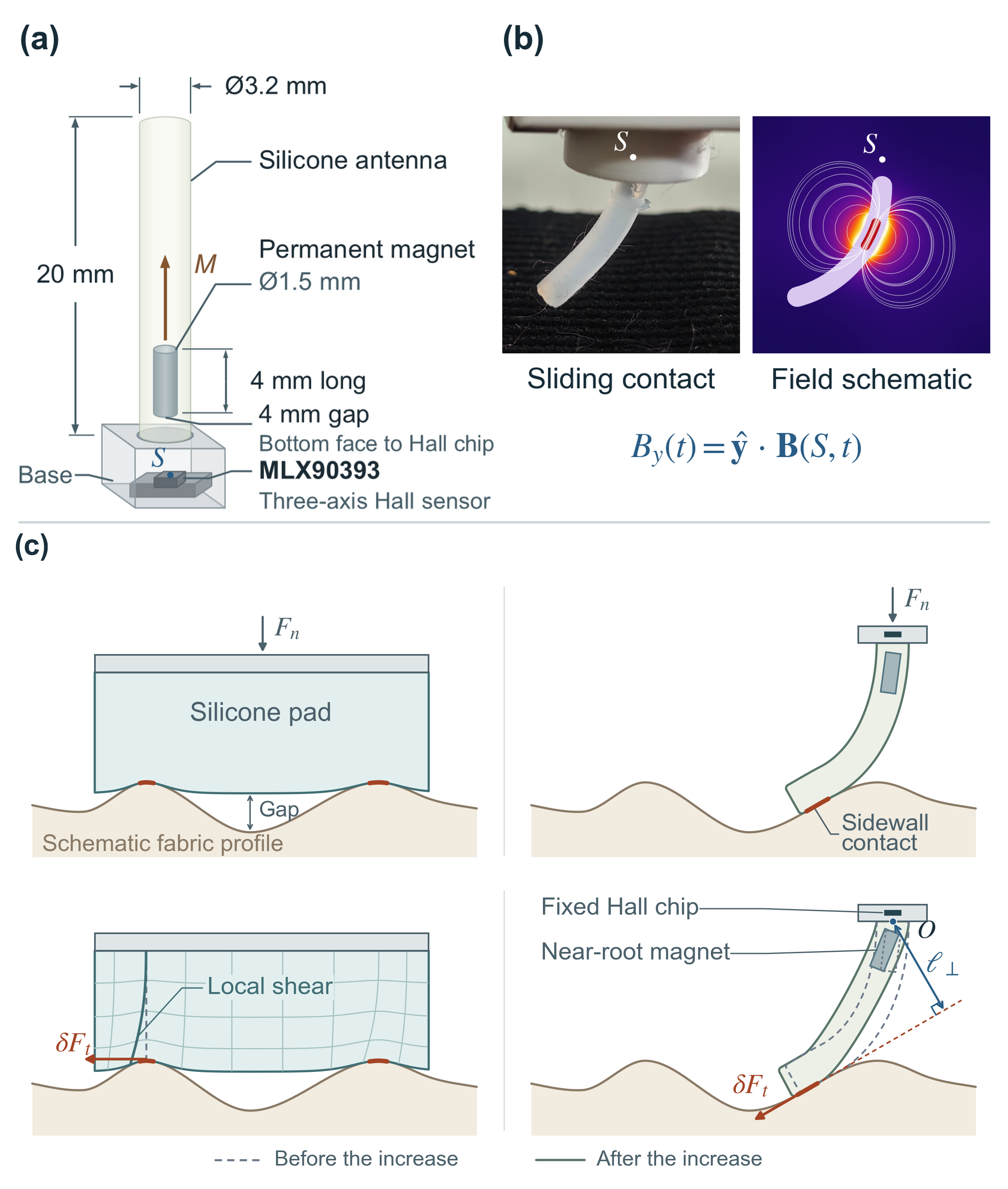}
  \caption{Sensor assembly, magnetic readout, and sliding contact. (a) Unloaded assembly. (b)
Distal sidewall contact during sliding and a magnetic field-line schematic for a similar bend.
(c) Schematic comparison of the planar silicone pad and the cilium under a light normal load
(upper row) and a tangential force increment (lower row). $S$ marks the Hall sensing point, and
$O$ marks the clamped root.}
  \label{fig:sensor}
\end{figure}

This sensor is based on our group's earlier electronic antenna~\cite{ren2025}, and both devices
use a flexible, hair-like probe whose bending changes the magnetic field at its base. The
sensing element is a compliant silicone cilium clamped at one end [Fig.~\ref{fig:sensor}(a)].
Its exposed cylindrical section is 20~mm long and 3.2~mm in diameter. A cylindrical permanent
magnet, 1.5~mm in diameter and 4~mm long, is embedded near the clamped root and magnetized along
the cilium toward its free end. A three-axis Hall sensor (MLX90393) is fixed in the base, with
its sensing point denoted by $S$. When the cilium is straight and unloaded, the magnet face
nearest the Hall chip is 4~mm from the chip.

In the fabric scans, the robot moved the sensor at a fixed height and a nominal speed of
6.0~mm/s along a straight path. The fabric was secured to a flat support
[Fig.~\ref{fig:sensor}(b)]. The forces acting on the cilium during sliding bend it about its
clamped root. For locally fixed contact geometry, a tangential force increment $\delta F_{t}$
changes the root bending moment according to
\[
  \lvert \delta M_{O,t} \rvert \simeq \ell_{\perp}\,\lvert \delta F_t \rvert ,
\]
where $\ell_{\perp}$ is the perpendicular distance from the clamped root $O$ to the line of
action of the force increment [Fig.~\ref{fig:sensor}(c)].

Bending translates and rotates the embedded magnet relative to the fixed Hall chip. Translation
changes the position sampled in the magnet's field, and rotation changes the field's projection
onto the chip's $y$-axis. The measured component is $B_{y}(t) = \hat{\mathbf{y}} \cdot
\mathbf{B}(S,t)$, where $\hat{\mathbf{y}}$ is the unit vector along the chip's $y$-axis. At a
loaded posture where the readout is sensitive to magnet motion, local variations in contact
force can therefore modulate $B_{y}(t)$.

We subtract the stationary, unloaded baseline $B_{y,0}$ to obtain $\Delta B_{y}(t) = B_{y}(t) -
B_{y,0}$. For fabric classification, we resample $|\Delta B_{y}(t)|$ at 333~Hz using the latest
valid reading at or before each resampling instant.

\subsection{Sliding Contact of a Fingertip Pad and a Cilium}
\label{subsec:contact}

We compare contact through the face of a fingertip pad with contact along the sidewall of a
single cilium. During a fabric scan, the cilium bends and a short segment of its distal sidewall
bears against the fabric [Fig.~\ref{fig:sensor}(b), left]. The field schematic on the right
shows the position of the near-root magnet relative to the fixed Hall sensing point $S$ for a
similar bend.

Figure~\ref{fig:sensor}(c) uses a planar silicone pad as a simplified fingertip. Under the
light normal load $F_n$ shown in the upper row, the pad bridges two adjacent crests, leaving a
gap above the trough. On the same surface profile, the cilium's sidewall can contact the exposed
flank below a crest. The lower row shows how a tangential force increment $\delta F_t$ acts at
each contact. At the pad--crest contact, it produces local shear in the silicone. At the
cilium--flank contact, it bends the cilium about its clamped root and moves the magnet relative
to $S$. Force variations along the flank can thus modulate the measured magnetic field component
$B_y(t)$ during sliding.

\subsection{Verification on a Triangular-Ridge Reference Surface}
\label{subsec:ridges}

\begin{figure}[!t]
  \centering
  \includegraphics[width=.86\columnwidth]{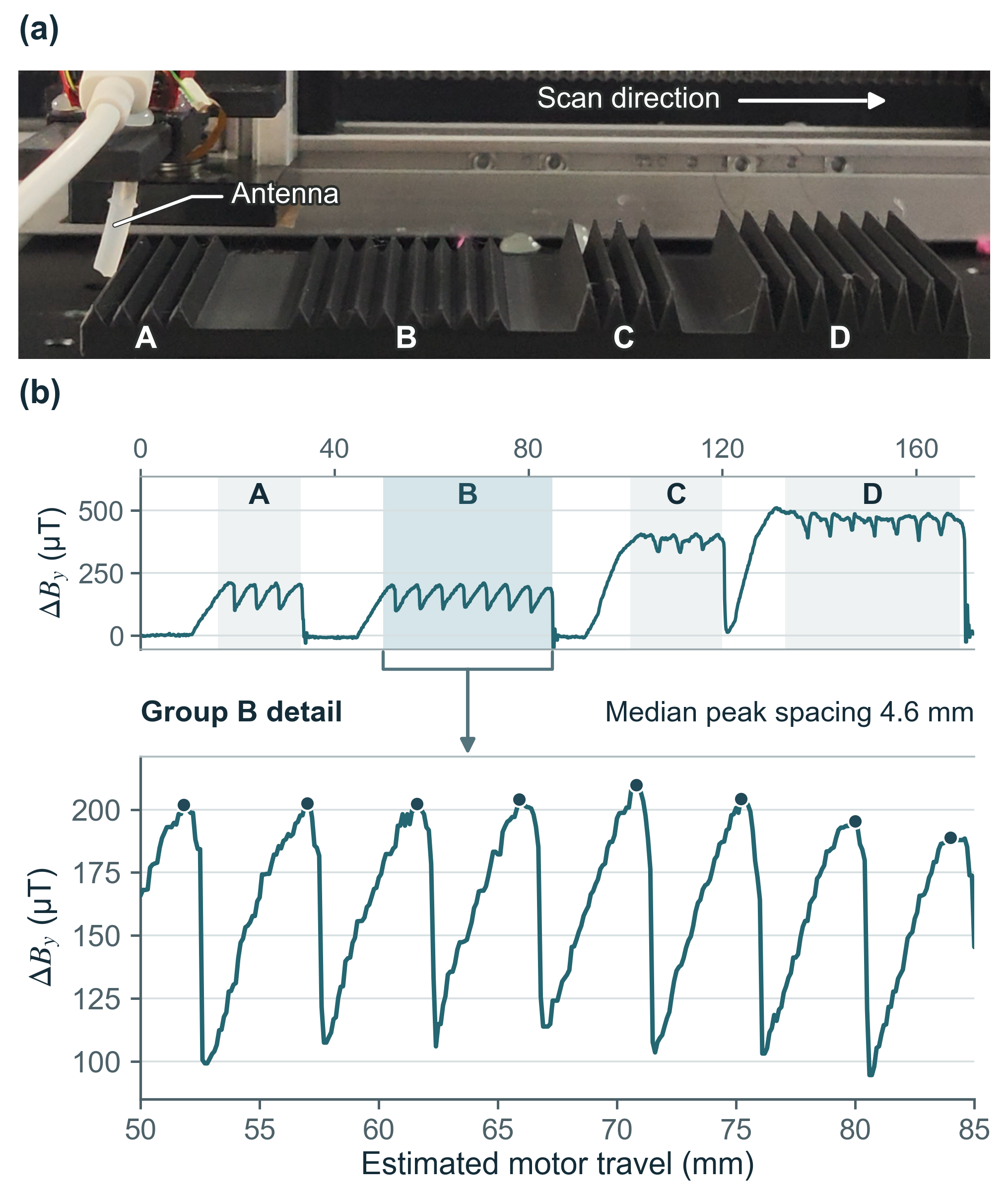}
  \caption{Triangular-ridge scan. (a) Cilium and ridge groups A--D. (b) Signed baseline-corrected
$y$-axis magnetic field over the 172-mm pass, with an enlarged view of group B (50--85~mm). Dots
mark the peaks used to calculate the intervals between adjacent peaks.}
  \label{fig:ridges}
\end{figure}

To verify the cilium's response to spatial changes along the scan path, we used a motorized
stage to slide it across a fixed plate with 24 triangular ridges arranged in four successive
groups (A--D) [Fig.~\ref{fig:ridges}(a)]. Figure~\ref{fig:ridges}(b) plots the signed,
baseline-corrected $y$-axis magnetic field $\Delta B_y$ against travel estimated from motor
pulses during a single 172-mm pass at approximately 6.0~mm/s. To obtain the spatial profile, we
took the median reading in each nonempty 0.10-mm travel bin, filled empty bins by linear
interpolation, and applied a three-bin moving median. Within the shaded intervals, the 95th
percentile of $\Delta B_y$ was similar in the two groups with a nominal ridge height of 4~mm
(209.0~\ensuremath{\upmu}T in A and 201.8~\ensuremath{\upmu}T in B). Farther along the scan
path, it rose to 403.0~\ensuremath{\upmu}T in group C (8-mm ridges) and
488.5~\ensuremath{\upmu}T in group D (10.5-mm ridges).

To assess response consistency within the same pass, we examined the eight consecutive ridges
in group B (50--85~mm). Using a minimum peak prominence of 12~\ensuremath{\upmu}T and a minimum
peak separation of 3.3~mm, we detected eight distinct magnetic peaks. The seven interpeak
distances ranged from 4.0 to 5.2~mm, with a median of 4.6~mm, close to the design median crest
spacing of 4.62~mm. The agreement in peak count and spacing indicates that successive ridge
responses remained discernible throughout this segment.

\section{Robotic Texture Recognition via CERA-Net}
\label{sec:cera}

We introduce the Causal Evidence Retention and Accumulation Network (CERA-Net) to classify
fabrics from magnetic tactile scans. The network encodes local waveform patterns and preceding
context in parallel. At each sample, it uses the fused features to determine how much prior
evidence to retain and how much new evidence to add.

\subsection{Windowed Feature Encoding and Gated Fusion}
\label{subsec:encoding}

\begin{figure}[!t]
  \centering
  \includegraphics[width=.95\columnwidth]{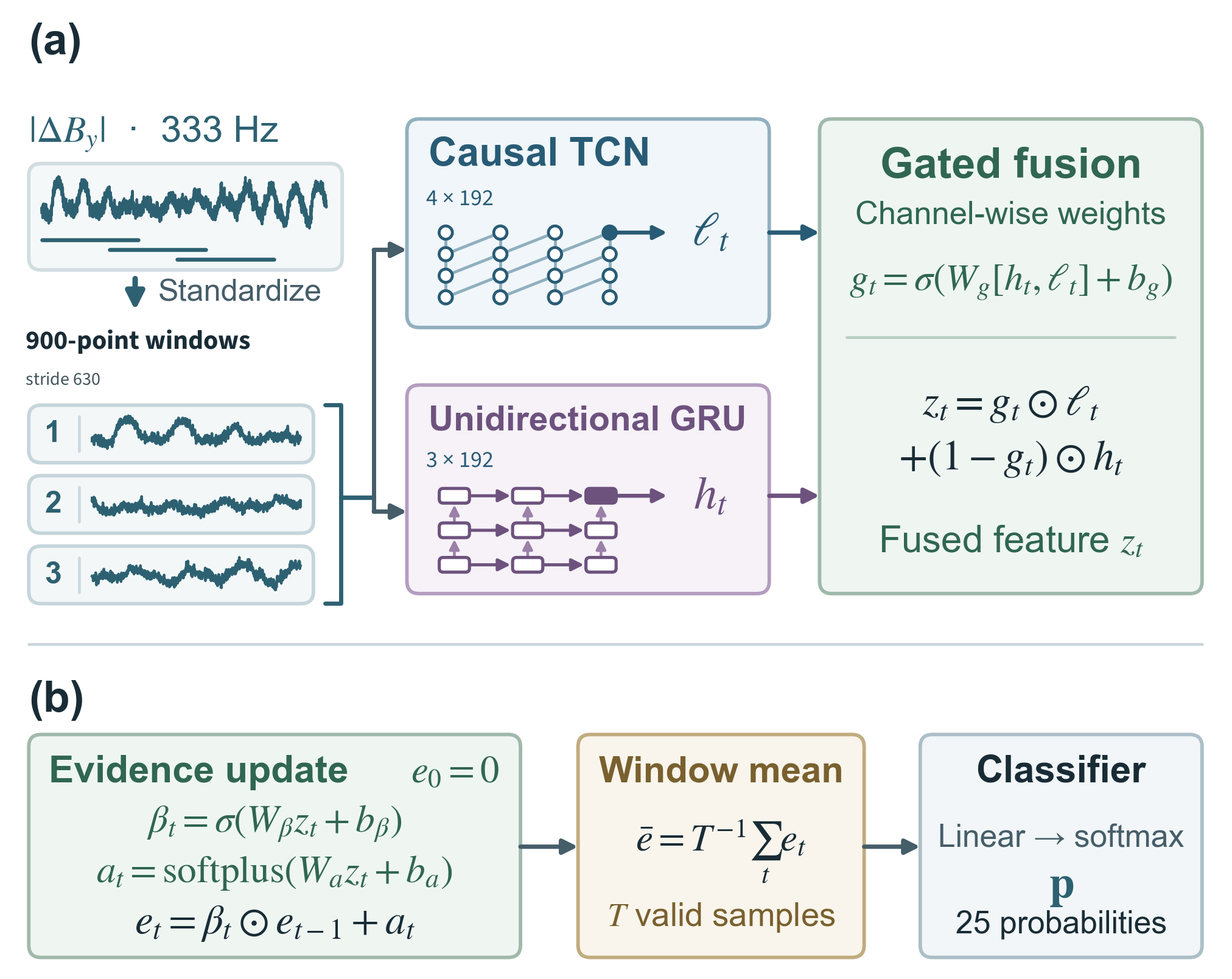}
  \caption{CERA-Net for 25-class fabric classification. (a) Overlapping windows from an example
scan, parallel feature encoding, and gated fusion. Encoder links are schematic. (b)
Within-window evidence retention and accumulation, valid-sample averaging, and classification.}
  \label{fig:cera}
\end{figure}

The input is the magnitude of the baseline-corrected $y$-axis magnetic signal, $|\Delta B_{y}|$,
resampled at 333~Hz as described in Section~\ref{subsec:design}. We standardize the signal using
the training-set mean of 422.26~\ensuremath{\upmu}T and standard deviation of
61.87~\ensuremath{\upmu}T. Each scan is divided into overlapping windows of up to 900 samples
with a stride of 630 samples [Fig.~\ref{fig:cera}(a)].

Each window is processed in parallel by a causal temporal convolutional network (TCN) and a
unidirectional gated recurrent unit (GRU). The TCN extracts a local waveform feature $\ell_{t}$
at sample $t$. It has four residual blocks with 192 channels per block, a kernel size of 5, and
dilation rates of 1, 2, 4, and 8. Its receptive field spans the current sample and up to 60
preceding samples. The GRU has three layers with 192 hidden units per layer and produces a
context feature $h_{t}$ from the sequence observed so far within the same window. Both features
at sample $t$ depend only on samples up to $t$.

\begin{figure*}[!t]
  \centering
  \newcommand{\fabricpanel}[2]{%
    \leavevmode\vbox{\hbox{\sffamily\bfseries\scriptsize (#1)}\kern1pt
      \hbox{#2}}}
  \begin{minipage}[c]{.23\textwidth}
    \centering
    \fabricpanel{a}{\includegraphics[width=\linewidth]{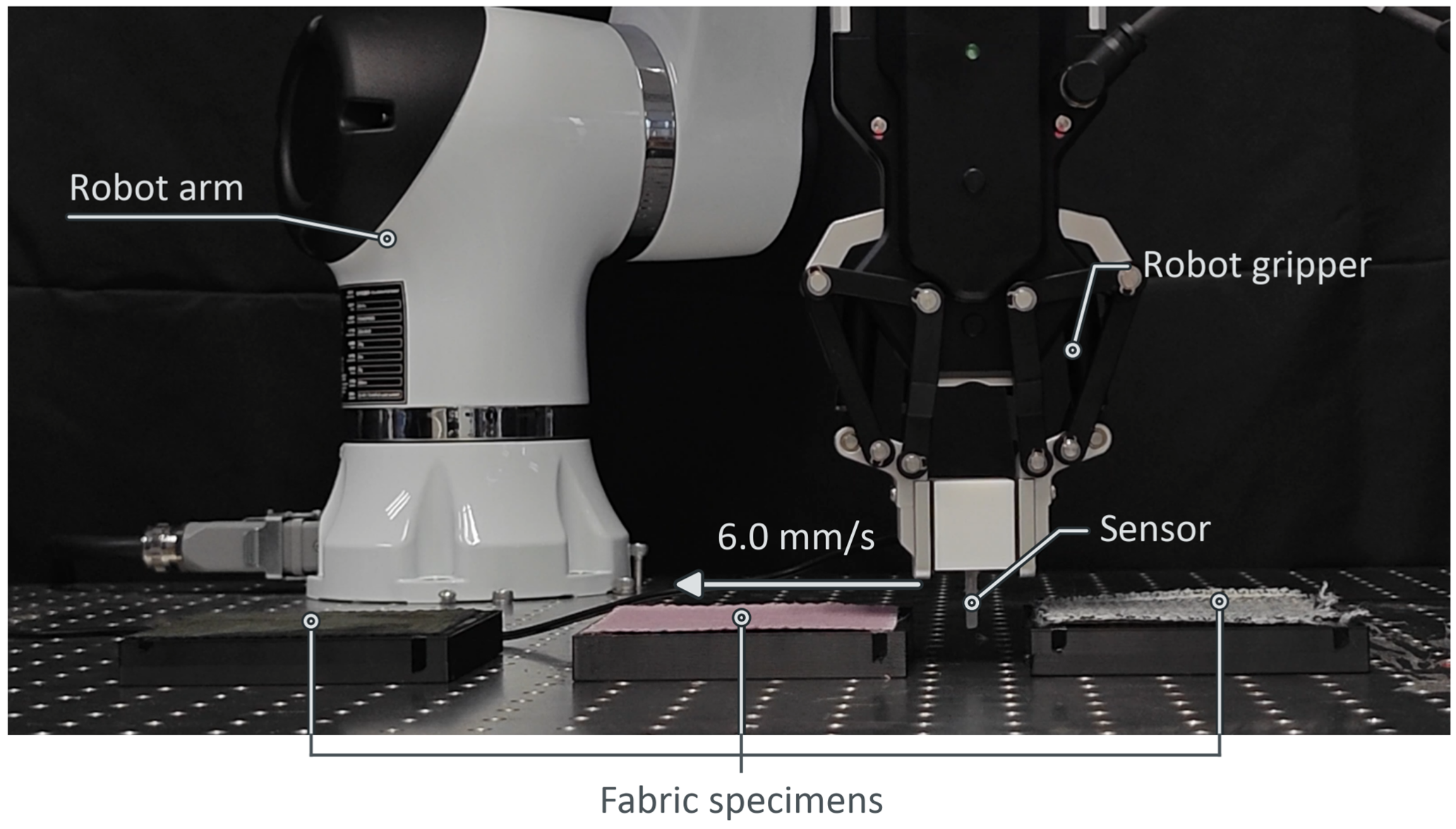}}\par\smallskip
    \fabricpanel{b}{\includegraphics[width=.68\linewidth]{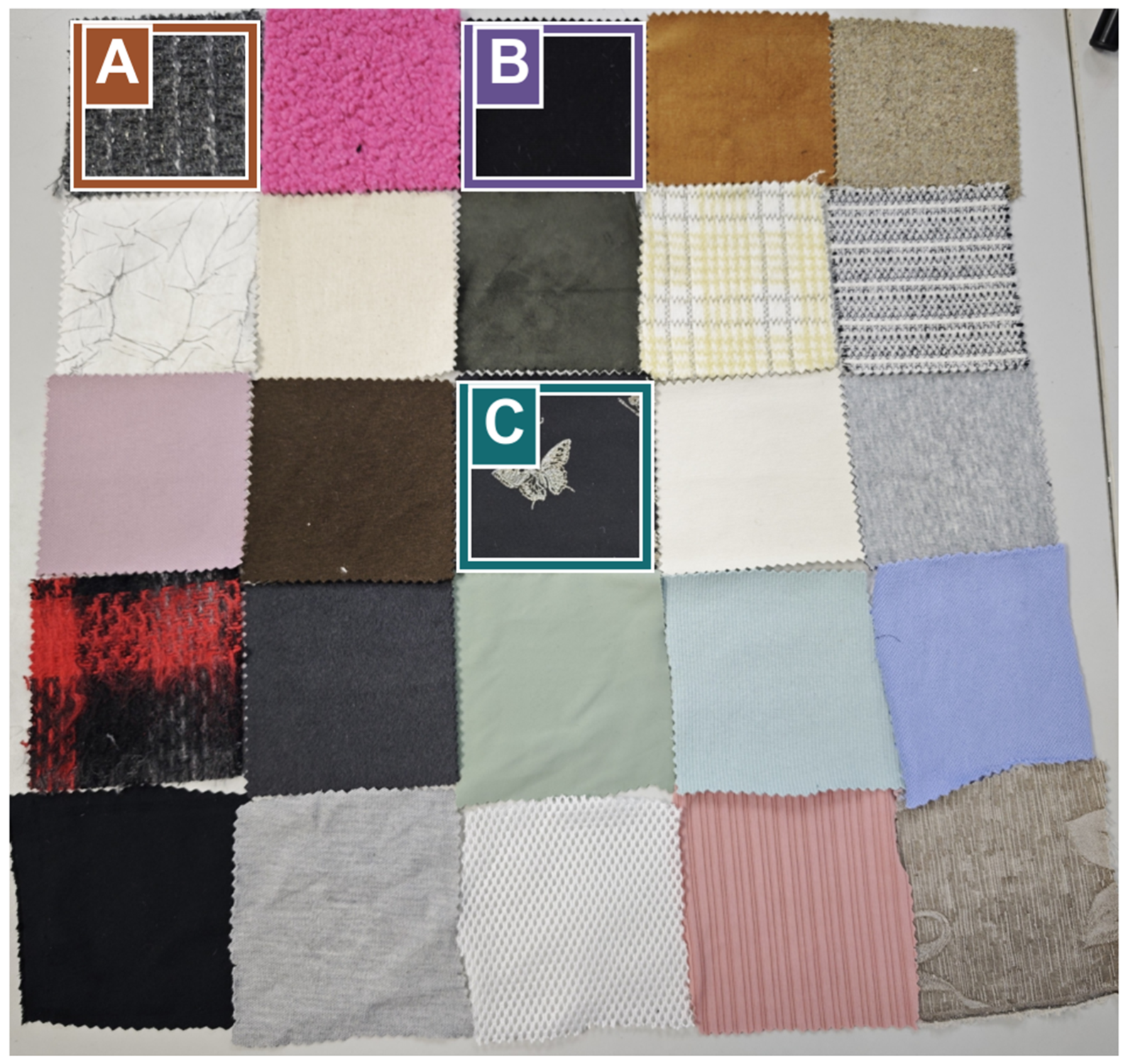}}
  \end{minipage}\hspace{.012\textwidth}%
  \begin{minipage}[c]{.588\textwidth}
    \begin{minipage}[t]{.452\linewidth}
      \vspace{0pt}\fabricpanel{c}{\includegraphics[width=\linewidth]{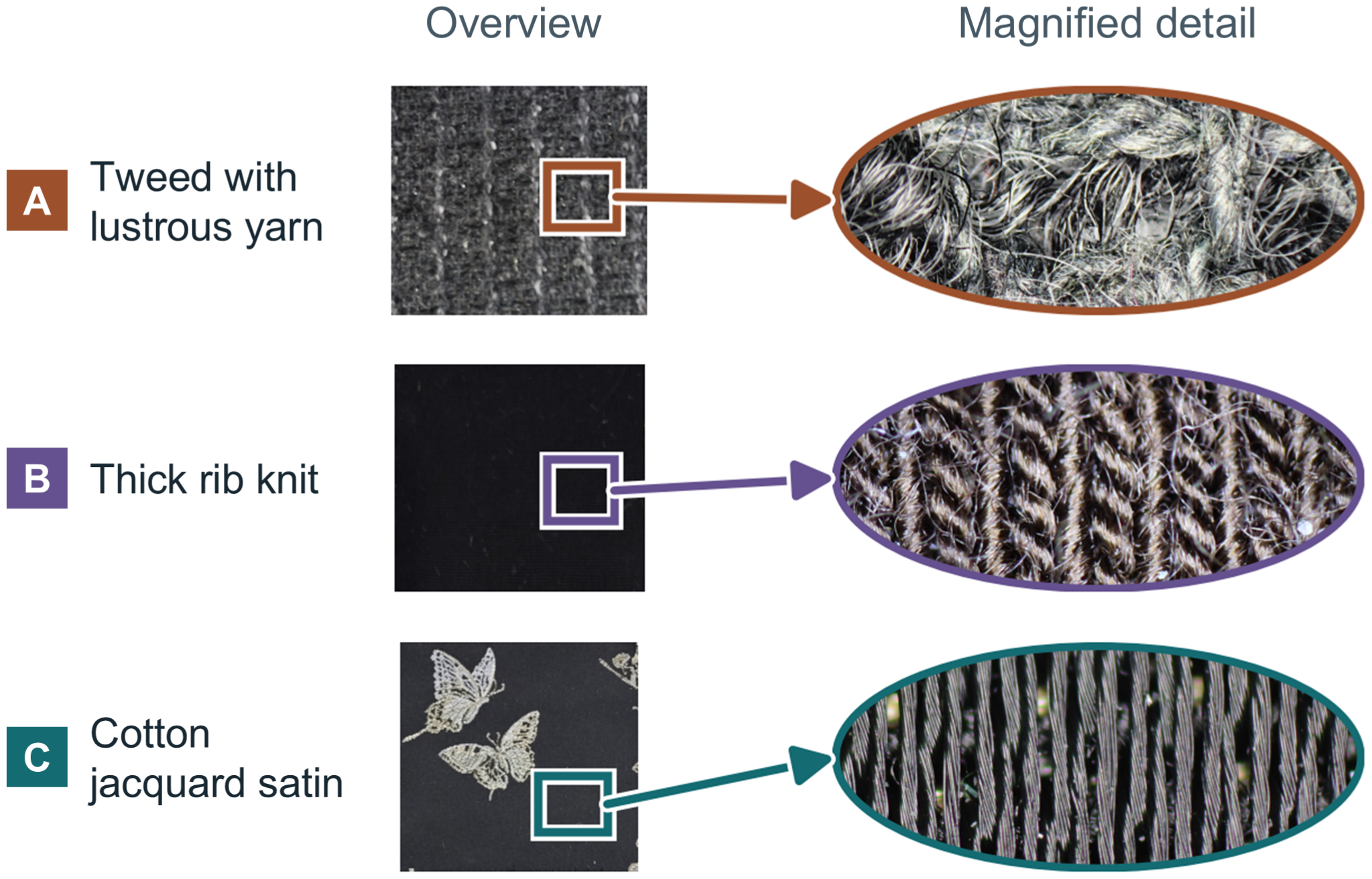}}
    \end{minipage}\hfill
    \begin{minipage}[t]{.527\linewidth}
      \vspace{0pt}\fabricpanel{d}{\includegraphics[width=\linewidth]{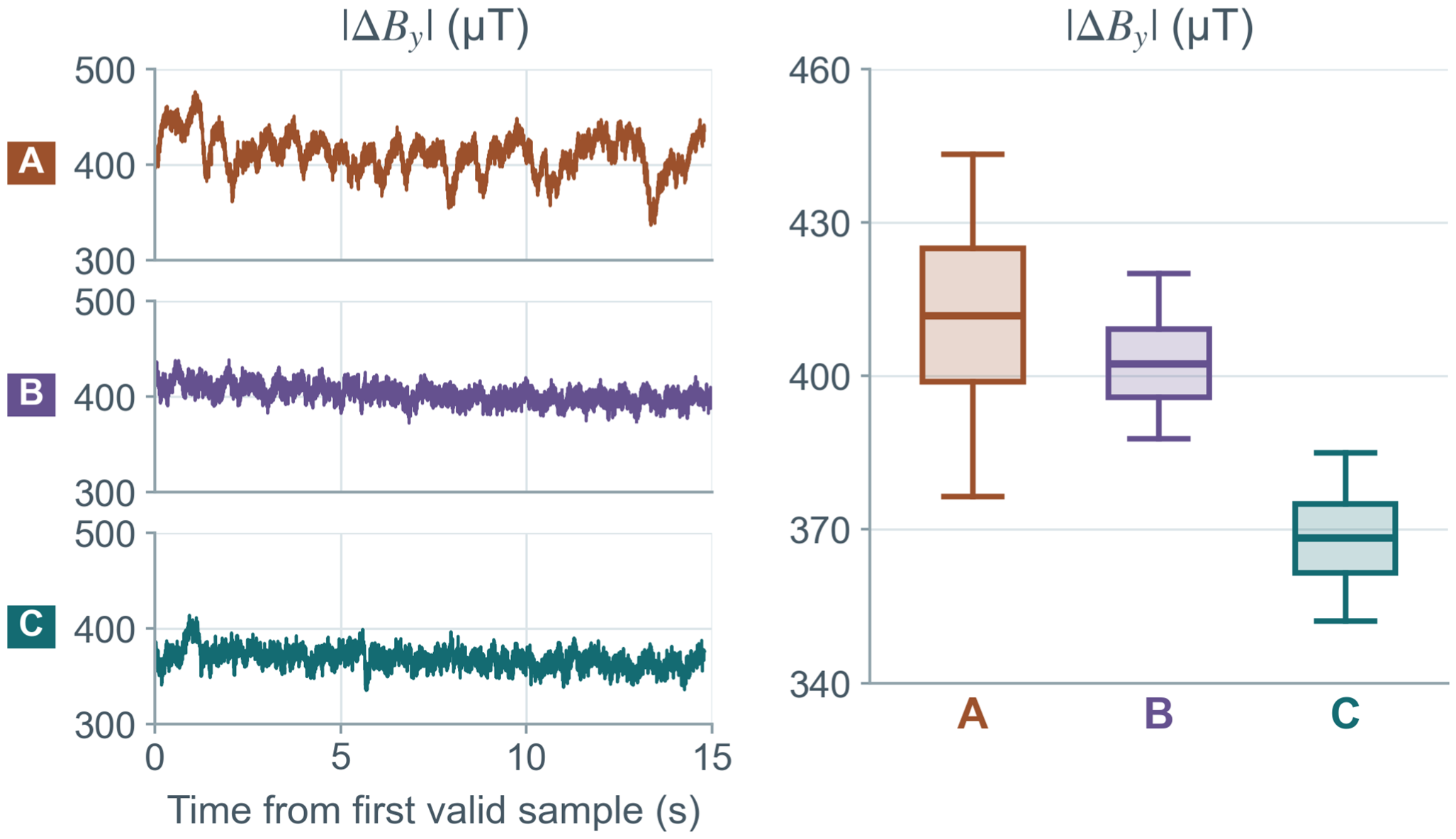}}
    \end{minipage}
  \end{minipage}
  \caption{(a) Experimental platform for robotic sliding. (b) Collection of 25 fabric types. (c)
Overview and magnified detail photographs of the three selected fabrics. (d) Response traces and
box plots from one scan per fabric. Boxes span the 25th to 75th percentiles, center lines mark
medians, and whiskers mark the 5th and 95th percentiles.}
  \label{fig:setup}
\end{figure*}

A learned gate assigns a weight to each feature channel at each sample. The gate $g_{t}$ and the
fused feature $z_{t}$ are computed as
\[
  \begin{aligned}
    g_t &= \sigma\bigl(W_g [h_t, \ell_t] + b_g\bigr), \\
    z_t &= g_t \odot \ell_t + (1-g_t) \odot h_t ,
  \end{aligned}
\]
where $[h_{t},\ell_{t}]$ denotes concatenation, $\sigma$ is the sigmoid function, and $\odot$
denotes element-wise multiplication. The gate lets the relative contribution of the local and
contextual features vary across samples and channels. The complete model has 1.27 million
trainable parameters.

\subsection{Evidence Accumulation and Scan Classification}
\label{subsec:accumulation}

Within each window, CERA-Net maps $z_{t}$ to a retention vector $\beta_{t}$ and a new evidence
vector $a_{t}$ [Fig.~\ref{fig:cera}(b)]. The evidence state starts from zero in each window and
is updated as
\[
  \begin{aligned}
    \beta_t &= \sigma(W_{\beta} z_t + b_{\beta}), \\
    a_t     &= \operatorname{softplus}(W_a z_t + b_a), \\
    e_t     &= \beta_t \odot e_{t-1} + a_t, \qquad e_0=0 .
  \end{aligned}
\]

The first term of the update controls how much of the previous evidence is retained in each
channel. The second term adds evidence derived from the fused feature at the current sample. For
a window $w$ with $T_{w}$ valid samples, we average its evidence states to obtain $\bar{e}_{w} =
T_{w}^{-1}\sum_{t=1}^{T_{w}} e_{w,t}$. A linear layer followed by softmax converts $\bar{e}_{w}$
into the window-level class probabilities $p_{w}$.

During training, each window inherits the label of its parent scan. The loss for a scan is the
weighted mean of its window-level cross-entropy losses, with each window weighted by its valid
sample count. At inference, we use the same weights to average the window probabilities,
\[
  p_{\mathrm{scan}} = \frac{\sum_w T_w p_w}{\sum_w T_w} ,
\]
and select the class with the highest scan-level probability.

When surface features recur along the sliding path, informative waveform patterns may already be
present in the initial portion of a scan. To examine classification with shorter observations,
we apply the trained model to prefixes of predetermined fractions using the same windowing and
probability aggregation as for complete scans (Section~\ref{subsec:comparison}).

\section{Experiments and Results}
\label{sec:experiments}

\subsection{Experimental Setup}
\label{subsec:setup}

To validate both the proposed cilia-inspired magnetic tactile sensor and the CERA-Net
classifier, we prepared one specimen of each of 25 fabric types. Figure~\ref{fig:setup}(a) shows
the robot gripper holding the sensor above a specimen secured to a flat support. We selected
three of the 25 fabrics in Fig.~\ref{fig:setup}(b) to illustrate the tactile signals recorded
during sliding.

The robot slid the distal sidewall of the cilium across each specimen along a straight path at a
fixed height and a nominal speed of 6.0~mm/s. A three-axis Hall sensor at the cilium base
recorded the magnetic field during each pass. For classification, we retained a contact interval
of approximately 90~mm and resampled the magnitude of the baseline-corrected $y$-axis signal at
333~Hz.

We collected 2,200 one-way scans, with 60--110 scans per specimen. We split the data by capture
group so that scans sharing an unloaded baseline stayed together. The training,
development-validation, and held-out sets contained 1,318, 442, and 440 scans, respectively,
with all 25 classes represented in each set.

\begin{figure*}[!t]
  \centering
  \includegraphics[width=.81\textwidth]{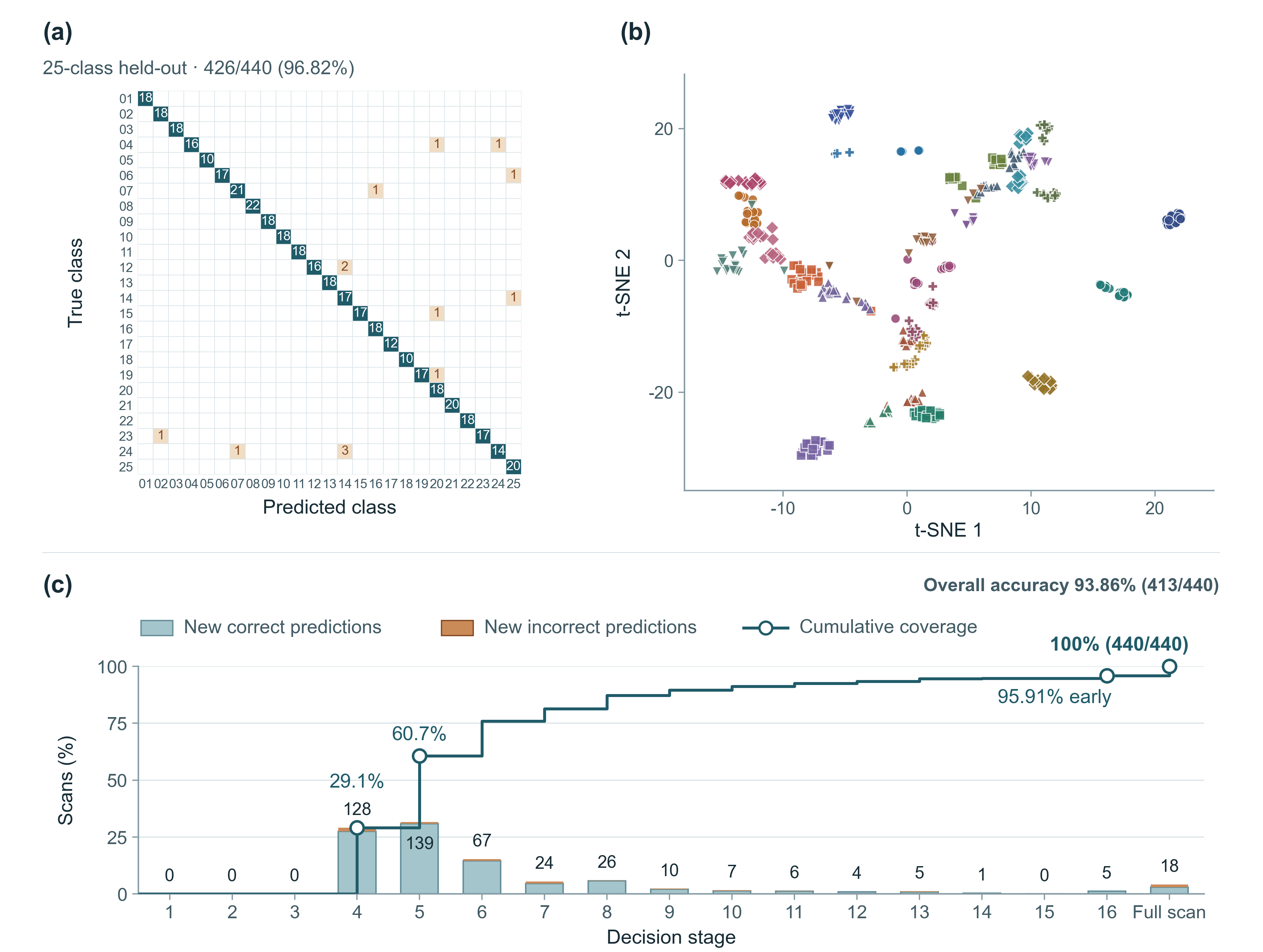}
  \caption{(a) Full-scan confusion matrix on the 440 held-out scans (426/440, 96.82\%). Blank
cells are zero. (b) t-SNE projection of the scan-level features for the same scans, with colors
and markers denoting fabric classes. (c) First decisions at 300-sample checkpoints or at
full-scan fallback in offline replay. Bars show correct and incorrect decisions (labels give
counts), and the line shows cumulative coverage.}
  \label{fig:classification}
\end{figure*}

\subsection{Verification of Fabric Texture Sensing}
\label{subsec:fabric-sensing}

We examined the tactile responses recorded as the cilium slid over three selected fabrics. The
magnified views in Fig.~\ref{fig:setup}(c) show loose surface fibers in the tweed with lustrous
yarn (A), knit loops in the thick rib knit (B), and parallel yarns in the cotton jacquard satin
(C). For each fabric, Fig.~\ref{fig:setup}(d) shows the magnitude of the baseline-corrected
$y$-axis magnetic signal, $|\Delta B_{y}|$, as a time trace and a box plot from one scan.

Among these scans, specimen A had the widest span between the 5th and 95th percentiles
(66.9~\ensuremath{\upmu}T), and specimen C had the lowest median (368.25~\ensuremath{\upmu}T).
The interquartile ranges of specimens A and B overlapped. In the time traces, specimen A
exhibited more pronounced peaks and troughs than specimen B. These examples illustrate the
differences in signal magnitude and waveform shape available to CERA-Net.
Section~\ref{subsec:classification} evaluates classification using this signal on held-out scans
from all 25 fabric classes.

\subsection{Fabric Classification with CERA-Net}
\label{subsec:classification}

Using complete scans as input, CERA-Net correctly classified 426 of the 440 held-out scans,
achieving an accuracy of 96.82\%. We selected the training epoch using the
development-validation split. The confusion matrix in Fig.~\ref{fig:classification}(a) shows
that all held-out scans were classified correctly in 16 of the 25 classes. The most frequent
error was assigning scans from class 24 to class 14, which occurred three times.
Figure~\ref{fig:classification}(b) shows a t-SNE projection of the scan-level features for the
same held-out scans.

In offline replay, we checked CERA-Net's predictions every 300 valid samples (0.90~s) using
thresholds selected on the development-validation set. We stopped reading a scan when the same
class led at four consecutive checks, each with a probability of at least 0.68 and a margin of
at least 0.40 over the runner-up. The rule labeled 267 of 440 scans by 4.50~s and 422 before
scan completion [Fig.~\ref{fig:classification}(c)]. With full-scan fallback for the remaining
18, mean signal observation time fell by 62.3\%, from 14.71 to 5.55~s. Overall accuracy was
93.86\% (413/440), compared with 96.82\% for full scans.

\subsection{Model Comparison}
\label{subsec:comparison}

\begin{figure}[!t]
  \centering
  \includegraphics[width=.86\columnwidth]{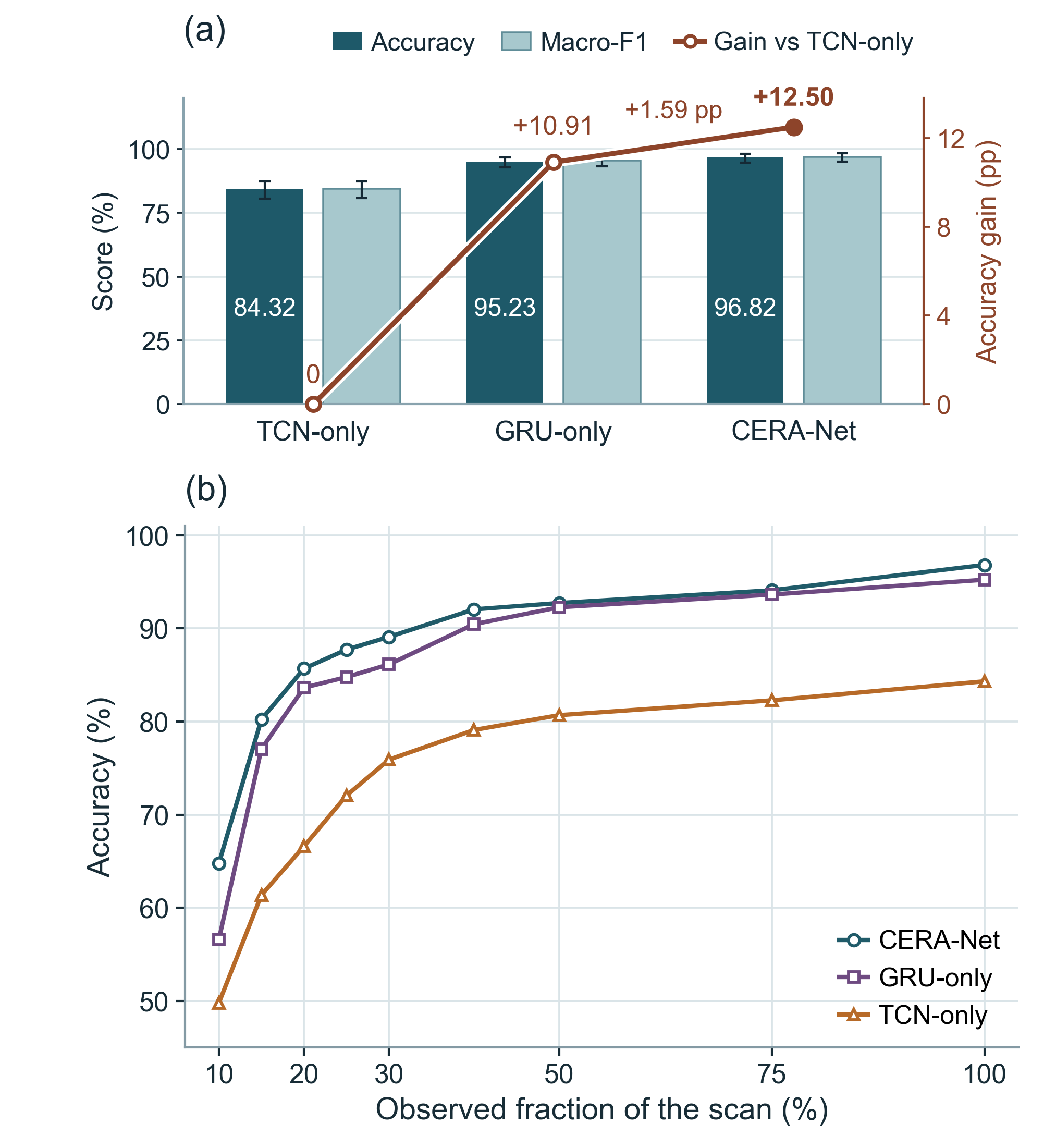}
  \caption{Comparison on 440 held-out scans. (a) Full-scan accuracy and macro-F1 with nominal 95\%
scan-level intervals (Wilson and 2,000-resample percentile bootstrap, respectively). The line
shows accuracy gains over TCN-only in percentage points. The final increment compares CERA-Net
with GRU-only. (b) Classification accuracy at fixed fractions of each scan, using the same
sliding-window probability aggregation as for full-scan evaluation.}
  \label{fig:comparison}
\end{figure}

We compared CERA-Net with separately trained GRU-only and TCN-only models using the same
capture-group split, signal windowing, 120-epoch training budget, and model-selection rule. On
the 440 held-out full scans, GRU-only achieved 95.23\% accuracy and TCN-only achieved 84.32\%.
CERA-Net's accuracy was 1.59 and 12.50 percentage points higher, respectively. CERA-Net
correctly classified 12 of the 21 scans misclassified by GRU-only and 56 of the 69 scans
misclassified by TCN-only. Table~\ref{tab:comparison} and Fig.~\ref{fig:comparison}(a) report
the full-scan comparison.

\begin{table}[!tb]
  \caption{Three-Model Comparison on the 440 Held-Out Scans}
  \label{tab:comparison}
  \centering
  \footnotesize
  \setlength{\tabcolsep}{2pt}
  \begin{tabular*}{\columnwidth}{@{\extracolsep{\fill}}lrrr@{}}
    \toprule
    Model & Accuracy (\%) & Macro-F1 & Parameters \\
    \midrule
    \begin{tabular}[t]{@{}l@{}}CERA-Net\\(TCN + GRU + gate + evidence)\end{tabular} & 96.82 & 0.9697 & 1,266,457 \\
    GRU-only & 95.23 & 0.9547 & 561,817 \\
    TCN-only & 84.32 & 0.8448 & 561,433 \\
    \bottomrule
  \end{tabular*}
\end{table}

We also evaluated all three models on fixed prefixes of the same held-out scans in offline
replay, as shown in Fig.~\ref{fig:comparison}(b). Using the first 10\% of each scan, CERA-Net,
GRU-only, and TCN-only achieved accuracies of 64.8\%, 56.6\%, and 49.8\%, respectively. With the
first half of each scan, CERA-Net reached 92.7\% accuracy.

\section{Discussion}
\label{sec:discussion}

To solve the problem of distinguishing fine fabric textures by touch, we used our cilia-inspired
magnetic tactile sensor to scan the fabrics and achieved 96.82\% accuracy with CERA-Net on 440
full test scans across 25 fabric classes [Fig.~\ref{fig:classification}(a)]. Each class was
represented by one specimen, and test scans were held out by capture group. The magnitude of the
baseline-corrected $y$-axis magnetic signal alone provided enough texture information to
distinguish the specimens across repeated scans.

Probe contact geometry influences which surface features contribute to the tactile signal. Yan
et al.~\cite{yan2022} used a curved magnetic film to help a fingertip conform to surface relief.
Our sensor makes localized contact through the distal sidewall of a single cilium. In the
surface profile shown in Fig.~\ref{fig:sensor}(c), adjacent crests support a planar pad under
light normal loading. The cilium sidewall can reach an exposed flank below those crests. During
sliding, tangential force on the sidewall bends the cilium and moves the magnet near its root
relative to the Hall sensor. Differences in flank shape could therefore affect the magnetic
response even when two surfaces have similar crests.

The long-term durability of the sensor remains to be evaluated. Cyclic sliding tests could track
wear on the cilium sidewall, with periodic measurements on the same reference surface to assess
the stability of the magnetic response over time. In our active sliding experiments, the cilium
bent as it encountered successive variations in fabric surface relief. CERA-Net distinguished
among the 25 fabric specimens using the time course of a single magnetic field component. These
results suggest that designers of active tactile probes can tailor the probe's contact region
and scanning motion to the surface features of interest, so that local structural differences
produce measurable changes in the signal.

\section{Conclusion}
\label{sec:conclusion}

This study shows that the Cilia-inspired magnetic tactile sensor captures local texture cues for
fabric classification during active sliding. Across 25 fabric classes, CERA-Net correctly
classified 426 of 440 held-out full scans (96.82\%), with a mean signal observation time of
14.71~s. In offline replay on the same scans, the early-decision rule with full-scan fallback
achieved 93.86\% overall accuracy with a mean signal observation time of 5.55~s. Contact
geometry can influence which surface features contribute to the magnetic signal, and scan speed
affects the time between encounters with successive features. Using the magnetic signal from a
single sliding cilium, CERA-Net distinguished the tested fabrics and, in offline replay, made a
prediction before the end of most scans.

\end{document}